\documentclass[11pt,a4paper]{article}

\usepackage[T1]{fontenc}
\usepackage{lmodern}
\usepackage[margin=2.5cm]{geometry}
\usepackage{amsmath,amssymb,amsthm}
\usepackage{booktabs}
\usepackage{graphicx}
\usepackage{enumitem}
\usepackage{xcolor}
\usepackage{algorithm}
\usepackage{algpseudocode}
\usepackage{multirow}
\usepackage[colorlinks=true,linkcolor=blue!50!black,citecolor=blue!50!black,urlcolor=blue!50!black]{hyperref}

\newtheorem{proposition}{Proposition}

\newtheorem{remark}{Remark}

\newcommand{\eps}{\varepsilon}
\newcommand{\Cset}{\mathcal{C}}
\newcommand{\At}{\tilde A}
\newcommand{\pbar}{\bar p}

\title{Navigating the Tropics with a Certificate:\\[1mm]
\large Sustainable-Rate Shields for Max-Plus Reinforcement Learning}
\author{Boussad ADDAD}
\date{December 2026}

\begin{document}
\maketitle

\begin{abstract}
Max-plus reinforcement learning trains schedulers for repetitive discrete event systems on an exact switched max-plus linear simulator \cite{addad2026a,addad2026b}. A neural policy trained this way beats a one-round model-predictive controller on repetitive job shops with due dates, without any search at decision time \cite{addad2026b}. Nothing in the training, however, guarantees that the learned controller keeps up with the demand: a policy that chooses, round after round, schedules that take longer than the demand period lets the backlog grow without bound. We show that the max-plus structure that makes the simulator fast also provides a certificate against this failure. For each instance we compute, by Karp's maximum cycle mean and a Kleene star, a set $S$ of schedules (modes) and a vector $v$ such that any switching among the modes of $S$ keeps every completion date below the envelope $nT_c+v+W$, where $T_c$ is the certified period ($T_c=T$, the demand period, whenever possible). An envelope shield checks a proposed schedule with one simulated round, resamples from the policy if needed and otherwise falls back to the best mode of $S$; for any controller, learned or not, the envelope then holds at every round as long as the realized durations do not exceed those used for certification.

On $3\times3$ to $10\times5$ shops (40 test instances per setting, exact and $\pm30\%$ durations, 5 training seeds) a certificate at the demand period exists for 62\% of the $3\times3$ instances (exhaustive search) and for all larger ones. Applied with one common certificate per instance to every method, the certificate is first a diagnostic: the share of rounds in which a method proposes a schedule that leaves the envelope predicts how much the shield lowers its cost (Spearman $\rho=-0.92$ over 54 method-settings), and EDD, least slack and SPT, which leave it in 33--61\% of the rounds, become 39--82\% cheaper once shielded. The learned policy leaves it in at most 2.1\% of the rounds, and never on the $10\times5$ shops, so that certification costs it between $-4.6\%$ and $+0.5\%$; the certified policy has a 8--56\% lower mean cost than the certified one-round MPC (significant in five of six settings) and decides in 0.2--0.5\,ms instead of 15--20\,ms. Training inside the shield gives policies that are not significantly different from those of plain training. With random durations the nominal guarantee is no longer formal: rounds start outside the envelope in up to 1.0\% (learned policy), 2.2\% (MPC) and 11\% (rules) of the cases. Widening the envelope by one period removes these violations for the learned policy and the MPC, and inflating the certified durations by 10\% brings the rules to at most 0.4\%, but the wider envelope also removes most of the repair of the rules. This trade-off points to a shield that tests against a tight envelope and certifies a wide one.
\end{abstract}

\noindent\textbf{Keywords:} max-plus algebra, switched max-plus linear systems, safe reinforcement learning, shielding, maximum cycle mean, job-shop scheduling, certified control.

%==============================================================================
\section{Introduction}
%==============================================================================

In a discrete event system governed by synchronization and delays, such as a manufacturing line, a job shop or a cyclic transport network, the event dates obey a linear recursion in the max-plus semiring as long as no resource is shared \cite{baccelli1992,heidergott2006}, and a \emph{switched} max-plus linear recursion once the conflicts on shared resources are resolved \cite{addad2012,vandenboom2006}. The pioneering work \emph{Learning in the Tropics} \cite{addad2026a} proposed to use this recursion as the environment of reinforcement learning (RL): one simulated round is a pass of additions and maxima over a sparse matrix, up to two orders of magnitude faster than event-driven or time-driven engines, and the resulting Markov decision process (MDP) is translation equivariant and has live modes by construction. The follow-up \emph{Deeper in the Tropics} \cite{addad2026b} replaced the linear dispatching score by a neural network on 19 features computed on the partial max-plus schedule, learned state-dependent release dates with a second network, trained both with proximal policy optimization (PPO), and showed that the greedy policy beats a non-myopic one-round model-predictive controller (MPC-1+) on repetitive job shops with due dates, without decision-time search, and transfers zero-shot to larger shops.

A learned controller is judged by its mean cost on test instances. For a repetitive system this leaves out a property that an operator cares about more than a few percent of cost: \emph{does the controller keep up with the demand?} If, round after round, it chooses schedules whose cycle time exceeds the demand period $T$, the backlog grows linearly and the lateness with it. Dispatching rules do this routinely (we will see that shortest-processing-time dispatching proposes such a schedule in more than half of the rounds on some shops), and nothing in a policy-gradient objective prevents a learned policy from doing it on instances unlike those it was trained on.

This paper shows that the max-plus model, which makes the simulator fast, also supplies a guarantee. The asymptotic growth rate of a max-plus linear system is the maximum cycle mean of its matrix \cite{baccelli1992,karp1978}, and the worst-case growth rate of a switched system over a set of modes is the maximum cycle mean of the elementwise maximum of their matrices \cite{gaubert1995}. From a set $S$ of modes whose combined cycle mean does not exceed the target period, a Kleene star gives a vector $v$ that defines an \emph{envelope} $s(n)\le nT_c+v+W$ for the state, invariant under every mode of $S$ and under every other mode that passes a one-round test. Enforcing this test at run time is a \emph{shield} in the sense of safe RL \cite{alshiekh2018}: it leaves the policy free inside the envelope and guarantees bounded backlog for any controller.

\paragraph{Contributions.}
\begin{enumerate}[leftmargin=*]
\item \emph{Sustainable-rate certificates for switched max-plus systems} (Section~\ref{sec:cert}). For each instance, a reference mode of smallest cycle time (exhaustive search on small shops, local search otherwise), a certified set $S$ built greedily under the constraint $\lambda(\bigoplus_{d\in S}\At(d))\le T_c$, and a sub-eigenvector $v$; a proposition gives the envelope, the resulting bound on lateness, and its extension to random durations bounded by $\pbar=(1+\delta)p$ and to a widened envelope (slack $\kappa T$).
\item \emph{An envelope shield and a monitor} (Section~\ref{sec:shield}). The shield accepts a proposed mode if one simulated round keeps the state in the envelope, otherwise resamples up to $K$ modes from the policy, and finally falls back to the best certified mode; the monitor measures, without intervening, how often a controller would leave the envelope. We also train the policy inside the shield (certified training).
\item \emph{A common certificate for all methods} (Section~\ref{sec:results}). On the six settings of \cite{addad2026a,addad2026b}, every baseline and the learned policy are run against the same certificate per test instance, uncertified and certified. This gives a diagnostic of the baselines, the cost of certification for each method, and a comparison of certified controllers.
\item \emph{Robust and widened certificates} (Section~\ref{sec:robust}). With $\pm30\%$ random durations we measure how often the nominal envelope is violated, and separate the effect of inflating the certified durations ($\delta$) from that of widening the envelope ($\kappa$).
\end{enumerate}

\paragraph{Related work.} Safe RL \cite{garcia2015} enforces constraints during learning or deployment, for instance with shields that override unsafe actions \cite{alshiekh2018}, Lyapunov functions \cite{chow2018,berkenkamp2017} or control barrier functions \cite{ames2019}. These approaches need a model of the safe set, which is usually the hard part. Here the safe set is an envelope of the event dates, and its construction is exact and cheap because the dynamics are max-plus linear in each mode: the certificate is a max-plus sub-eigenvector, the analogue of a common Lyapunov function, and its existence is decided by maximum cycle means \cite{baccelli1992,karp1978,gaubert1995,butkovic2010}. Max-plus systems have been controlled by model predictive control \cite{deschutter2001,vandenboom2006}, and stability of switched max-plus systems has been studied through their growth rates \cite{gaubert1995,gaubert1999}; we use these results as a run-time guarantee wrapped around a learned policy, and measure what the guarantee costs. Deep RL for job-shop scheduling and the max-plus formulation are reviewed in \cite{addad2026a,addad2026b}.

%==============================================================================
\section{Background: Max-Plus Reinforcement Learning}\label{sec:background}
%==============================================================================

This section recalls the model of \cite{addad2026a} and the policy of \cite{addad2026b}; proofs, the simulation benchmark and the design choices of the policy are given there.

\subsection{Max-plus algebra and switched max-plus linear systems}
The max-plus semiring has addition $a\oplus b=\max(a,b)$ and multiplication $a\otimes b=a+b$, with zero $\eps=-\infty$ and unit $0$; for matrices $(A\otimes x)_i=\max_k(A_{ik}+x_k)$ and $(A\oplus B)_{ik}=\max(A_{ik},B_{ik})$. For a square matrix $A$, the \emph{Kleene star} is $A^*=I\oplus A\oplus A^{2}\oplus\cdots$; it is finite if and only if no circuit of the precedence graph of $A$ (arc $k\to i$ of weight $A_{ik}$) has positive weight, and it is then the matrix of longest path weights. The \emph{maximum cycle mean}
\[
\lambda(A)=\max_{\text{circuits }c}\frac{\text{weight}(c)}{\text{length}(c)}
\]
is the max-plus spectral radius of $A$: for an irreducible $A$ the recursion $x(n+1)=A\otimes x(n)$ grows as $x(n)/n\to\lambda(A)$, and $A\otimes v=\lambda(A)+v$ has a finite solution $v$ \cite{baccelli1992,heidergott2006}. Karp's algorithm computes $\lambda(A)$ in $O(n^3)$ for an $n\times n$ matrix \cite{karp1978}. Max-plus products are \emph{monotone} ($A\le A'$, $x\le x'$ entrywise imply $A\otimes x\le A'\otimes x'$) and \emph{homogeneous} ($A\otimes(x+c)=A\otimes x+c$ for a scalar $c$).

In a network of conflicting timed event graphs (NCTEG \cite{addad2012}) the resolutions $d_n$ of the conflicts in round $n$ select a timed event graph, and the event dates obey the switched max-plus linear recursion
\begin{equation}
x(n+1)=A_0(d_n)\otimes x(n+1)\;\oplus\;A_1\otimes x(n)\;\oplus\;B\otimes u(n+1),\qquad y(n+1)=C\otimes x(n+1),
\label{eq:smpl}
\end{equation}
whose smallest solution, when $A_0(d_n)$ has no circuit, is $x(n+1)=A_0(d_n)^*\otimes\big(A_1\otimes x(n)\oplus B\otimes u(n+1)\big)$, computed by one pass over the arcs in topological order.

\subsection{The repetitive job shop with due dates}\label{sec:jobshop}
A job shop has $J$ jobs and $M$ machines; job $j$ visits every machine once along its route $\mu(j,1),\dots,\mu(j,M)$ with nominal durations $p_{jk}$, and every job is processed once per round $n=0,\dots,N-1$. The resolution of the conflict on machine $m$ is the order of the operations of the round on it. A job starts its batch of round $n$ after its previous batch and after its release date $u_j(n)$, and the batch is due at $Z_j(n)$. The cost of a round is the asymmetric tracking cost
\begin{equation}
c_n=\sum_{j=1}^{J}w\big(\delta_j(n)\big)\,\delta_j(n)^2,\qquad \delta_j(n)=y_j(n)-Z_j(n),\qquad w=3\ \text{if}\ \delta>0,\ 1\ \text{otherwise},
\label{eq:cost}
\end{equation}
summed over $N=8$ rounds, where $y_j(n)$ is the completion date of the batch. The demand period is $T=1.1\max_m(\text{load of }m)$ and the due dates are $Z_j(n)=nT+P_j+U_j(n)$ with $P_j=\sum_kp_{jk}$ and $U_j(n)\sim\mathcal U(0,T)$. Realized durations are the nominal ones (exact settings) or the nominal ones times independent $\mathcal U(0.7,1.3)$ factors ($\pm30\%$ settings); controllers decide with the nominal durations and observe the realized dates after each round.

\subsection{The MDP, sequential conflict resolution and the policy}\label{sec:mdp}
The state at the start of round $n$ contains the completion dates of the previous batches, the dates at which the machines become free, and the due dates; the action is a release date per job and the mode $d_n$; the transition is \eqref{eq:smpl} and the cost is \eqref{eq:cost}. Two properties proved in \cite{addad2026a} shape the method: \emph{translation equivariance} (shifting all dates and due dates shifts the outputs and leaves the cost unchanged) and \emph{liveness by sequence encoding} (machine orders obtained as the restrictions of one sequence of all operations, in which every job's operations appear in route order, give a mode without circuit in $A_0$).

The mode is built by Giffler--Thompson conflict resolution \cite{giffler1960}: at each step, the operation of smallest earliest completion identifies a machine $m^\star$, the \emph{conflict set} $\Cset_t$ gathers the unscheduled operations on $m^\star$ that could start before that completion, and the policy picks one of them. In \cite{addad2026b} the choice is a softmax over the conflict set of a score $s_\theta(o)$ given by a two-layer perceptron (19--32--32--1, $\tanh$, 1\,729 parameters) applied to 19 dimensionless features of the operation computed on the partial max-plus schedule; the release date of job $j$ is
\[
u_j(n)=\max\big(u_j(n-1),\,Z_j(n)-P_j-\tau_j(n)\big),\qquad \tau_j(n)=0.5\,T\,\mathrm{softplus}\big(\mu_\psi(r_j(n))+\sigma\xi\big),
\]
with $\mu_\psi$ a second perceptron (11--16--1) of a per-job state $r_j(n)$. Both heads are trained jointly by PPO \cite{schulman2017} with one probability ratio per resolved conflict set and per release decision, an advantage baseline shared by the rollouts of an instance, and a Polyak average of the parameters \cite{polyak1992}; at test time the policy is greedy. Since $\tau_j(n)\ge0$ and $Z_j(n)-P_j\le nT+T$, every release date satisfies
\begin{equation}
u_j(n)\le nT+T,
\label{eq:release_bound}
\end{equation}
and so do the release dates of all baselines, which use the same rule with a constant offset. This is the only property of the release policy that the certificate needs.

%==============================================================================
\section{Sustainable-Rate Certificates}\label{sec:cert}
%==============================================================================

\subsection{The reduced round matrix}
Only the last completion of each job and the last completion on each machine matter for the next round. Let $s(n)\in\mathbb R^{J+M}$ be the \emph{state after $n$ rounds}: the completion date of the batch of each job (first $J$ components) and the date at which each machine becomes free (last $M$ components), with $s(0)=0$. For a mode $d$, encoded as a sequence of the $JM$ operations, and durations $p$, define the \emph{reduced round matrix} $\At(d)\in\mathbb R_{\max}^{(J+M)\times(J+M)}$ whose entry $\At(d)_{ik}$ is the weight of the longest path from state component $k$ to state component $i$ through the operations of the round (or $\eps$ if there is none). It is obtained by one pass over the sequence: start from the identity, and for each operation $(j,k)$ on machine $m$ replace rows $j$ and $J+m$ by $p_{jk}$ plus their elementwise maximum. With the release dates appended to the job components,
\begin{equation}
s(n+1)=\At(d_n)\otimes\big(s(n)\oplus\bar u(n)\big),\qquad \bar u(n)=\big(u_1(n),\dots,u_J(n),\eps,\dots,\eps\big),
\label{eq:reduced}
\end{equation}
which is \eqref{eq:smpl} restricted to the dates that the next round reads. By monotonicity, $\At(d)$ is nondecreasing in the durations: if the realized durations satisfy $p'\le\pbar$ entrywise, then $\At_{p'}(d)\le\At_{\pbar}(d)$.

The cycle mean $\lambda(\At(d))$ is the period at which mode $d$ can be repeated: repeating $d$ with releases that do not bind, $s(n)/n\to\lambda(\At(d))$. Every mode contains the circuit of each machine (its operations in sequence) and the circuit of each job (its batch $n+1$ follows its batch $n$), hence
\begin{equation}
\lambda(\At(d))\ \ge\ \max\Big(\max_m\sum_{(j,k):\mu(j,k)=m}p_{jk},\ \max_jP_j\Big)
\label{eq:lb}
\end{equation}
for every $d$. With $T=1.1\times$ the largest machine load, the machine term is $0.909\,T$: the demand leaves a 10\% margin on the bottleneck, but a mode can still need more than $T$ because of the interplay of routes and orders, or because a job's own work exceeds $T$.

\subsection{Reference mode, certified set and envelope}
\paragraph{Reference mode.} We look for a mode $d^\star$ of smallest cycle time. On $3\times3$ shops all $9!/(3!)^3=1\,680$ sequences are enumerated, so $d^\star$ is exact. On larger shops a first-improvement local search with random insertion moves (every permutation of the multiset of job indices is a live mode) starts from the best of a pool of candidate modes, and stops after a fixed number of moves or when it reaches the lower bound \eqref{eq:lb}. The \emph{certified period} is $T_c=\max(T,\lambda(\At(d^\star)))$; an instance is \emph{certified at the demand period} when $T_c=T$.

\paragraph{Certified set.} A single mode would make a poor controller. The candidate pool contains $d^\star$, the modes produced by the dispatching rules in a nominal episode, and random-priority Giffler--Thompson modes. Starting from $S=\{d^\star\}$ and $A_S=\At(d^\star)$, the candidates are tried in a fixed order and added whenever
\begin{equation}
\lambda\big(A_S\oplus\At(d)\big)\le T_c,
\label{eq:greedy}
\end{equation}
in which case $A_S\gets A_S\oplus\At(d)$. By the theorem of Gaubert \cite{gaubert1995}, $\lambda(\bigoplus_{d\in S}\At(d))$ is the worst-case growth rate of the switched system over all sequences of modes of $S$; condition \eqref{eq:greedy} thus keeps every switching among the modes of $S$ sustainable at period $T_c$.

\paragraph{Sub-eigenvector and envelope.} Since $\lambda(A_S-T_c)\le0$, the star $(A_S-T_c)^*$ is finite, and
\begin{equation}
v=(A_S-T_c)^*\otimes0,\qquad v_i=\max_k\big((A_S-T_c)^*\big)_{ik}\ \ge0,
\label{eq:v}
\end{equation}
satisfies $(A_S-T_c)\otimes v\le v$, i.e.\ $\At(d)\otimes v\le v+T_c$ for every $d\in S$: $v$ is a common max-plus sub-eigenvector of the modes of $S$. Define
\begin{equation}
W=\max\Big(\max_i(-v_i),\ T-\min_{j\le J}v_j\Big),\qquad \text{envelope:}\quad s(n)\le nT_c+v+W+\kappa T,
\label{eq:envelope}
\end{equation}
where $\kappa\ge0$ is an optional slack in units of the period. A mode $d$ outside $S$ is \emph{admissible} if $\At(d)\otimes v\le v+T_c$, a test that costs one simulated round from the state $v$.

\begin{proposition}[Certified envelope]\label{prop:env}
Let $\pbar$ be the durations used to build the certificate, and assume that the realized durations of every round are at most $\pbar$ entrywise, that $s(0)=0$, and that the release dates satisfy \eqref{eq:release_bound}. Let $d_0,d_1,\dots$ be any sequence of modes such that, for every $n$, either $d_n$ is admissible (in particular $d_n\in S$), or the state obtained from $s(n)$ by one round of $d_n$ with durations $\pbar$ satisfies the envelope at $n+1$. Then for all $n\ge0$,
\[
s(n)\le nT_c+v+W+\kappa T .
\]
If moreover $T_c=T$, the lateness of every batch is bounded uniformly in $n$: $\delta_j(n)\le T+v_j+W+\kappa T-P_j$.
\end{proposition}

\begin{proof}
Let $c=W+\kappa T$. For $n=0$, $s(0)=0\le v+c$ because $c\ge W\ge\max_i(-v_i)$. Assume $s(n)\le nT_c+v+c$. By \eqref{eq:release_bound} and $T_c\ge T$, $u_j(n)\le nT_c+T\le nT_c+v_j+c$ since $c\ge W\ge T-v_j$; hence $s(n)\oplus\bar u(n)\le nT_c+v+c$. If $d_n$ is admissible, monotonicity of \eqref{eq:reduced} in the durations and in the argument, and homogeneity, give
$s(n+1)\le\At_{\pbar}(d_n)\otimes(nT_c+v+c)=nT_c+c+\At_{\pbar}(d_n)\otimes v\le(n+1)T_c+v+c$.
Otherwise, the round with durations $\pbar$ from the actual state and release dates satisfies the envelope at $n+1$ by assumption, and the realized round is not later by monotonicity. For the lateness, $y_j(n)=s_j(n+1)\le(n+1)T+v_j+c$ and $Z_j(n)\ge nT+P_j$.
\end{proof}

\begin{remark}[Robust certificates and widened envelopes]\label{rem:robust}
The proposition separates two parameters. The \emph{robustness margin} $\delta$ sets $\pbar=(1+\delta)p$: the guarantee then covers every realization with durations at most $1+\delta$ times the nominal ones, at the price of a larger reference cycle time, $\lambda(\At_{\pbar}(d^\star))=(1+\delta)\lambda(\At_p(d^\star))$; by \eqref{eq:lb}, certification at the demand period is impossible for $\delta>0.1$. The \emph{slack} $\kappa$ raises the envelope by a constant: by homogeneity, every admissible mode keeps the shifted envelope invariant, so the guarantee holds for every $\kappa\ge0$, with a weaker bound. Neither parameter alone makes the nominal certificate valid for durations beyond $\pbar$.
\end{remark}

\begin{remark}[Cost]
Building $\At(d)$ takes $O(JM(J+M))$ operations, Karp's algorithm $O((J+M)^3)$, the star $O((J+M)^3)$. On a $10\times5$ shop these are $15\times15$ matrices; a certificate takes milliseconds per candidate mode, and the run-time test of the shield is one simulated round.
\end{remark}

%==============================================================================
\section{Shields, Monitor and Certified Training}\label{sec:shield}
%==============================================================================

\paragraph{Envelope shield.} At the start of round $n$, the controller proposes release dates and a mode $d$. The shield simulates one round of $d$ from the actual state with durations $\pbar$ and accepts $d$ if the result satisfies the envelope at $n+1$. Otherwise, if the controller is a stochastic policy, it samples up to $K$ further modes from it (keeping its release dates) and accepts the first one that passes; if none does, or if the controller is deterministic ($K=0$), it executes the mode of $S$ with the lowest nominal round cost from the current state. The modes accepted by the test and the fallback modes both satisfy the condition of Proposition~\ref{prop:env}, so the envelope holds at every round for any base controller (Algorithm~\ref{alg:shield}). Release dates are never modified. An \emph{invariant shield}, which accepts only admissible modes ($\At(d)\otimes v\le v+T_c$), is state-independent and much more conservative; we use the envelope shield throughout.

\begin{algorithm}[!htbp]
\caption{Envelope shield for round $n$}\label{alg:shield}
\small
\begin{algorithmic}[1]
\Require certificate $(S,v,T_c,W,\pbar)$, slack $\kappa$, state $s(n)$, base controller, resampling budget $K$
\State $(u,d)\gets$ base controller; \ $\beta\gets(n+1)T_c+v+W+\kappa T$
\If{$\mathrm{round}_{\pbar}(s(n),u,d)\le\beta$} \Return $(u,d)$ \EndIf
\For{$k=1,\dots,K$} \Comment{only for a stochastic policy}
  \State $d'\sim$ policy; \ \textbf{if} $\mathrm{round}_{\pbar}(s(n),u,d')\le\beta$ \textbf{then return} $(u,d')$
\EndFor
\State \Return $\big(u,\ \arg\min_{d\in S}\text{nominal cost of the round}(s(n),u,d)\big)$
\end{algorithmic}
\end{algorithm}

\paragraph{Monitor.} To measure how a controller behaves with respect to a certificate without changing its decisions, a monitor runs it uncertified and records, at every round, whether the proposed mode would be rejected by the envelope test (\emph{leave share}), whether the round starts outside the envelope (\emph{outside share}), and the largest excess over the envelope in units of $T$. The monitor draws no random numbers, so the controller's costs are unchanged.

\paragraph{Violations.} When the realized durations exceed $\pbar$ (random durations with a nominal certificate), Proposition~\ref{prop:env} no longer applies and the state can start a round outside the envelope; we count such rounds as \emph{violations}. With exact durations and $\pbar=p$ there must be none.

\paragraph{Certified training.} The shield can also be used during training. For every training instance a certificate is built (candidate pool of the rules and 20 random modes, 500 local-search moves), every exploratory rollout runs inside the envelope shield with $K=20$, and when the shield replaces a proposed mode, the routing decisions of the rejected proposal are dropped from the PPO batch (they were not executed), while its release decisions, which were executed, are kept. The policy thus learns only from schedules that stay within the envelope.

%==============================================================================
\section{Experimental Setup}\label{sec:setup}
%==============================================================================

\paragraph{Settings and protocol.} As in \cite{addad2026a,addad2026b}: $3\times3$, $6\times4$ and $10\times5$ shops, routes uniformly random, durations uniform integers in $\{1,\dots,9\}$, $N=8$ rounds, exact or $\pm30\%$ durations; 40 test instances per setting, 5 noise realizations per instance in the noisy settings (common to all methods), 12 tuning instances for model selection. The policy of \cite{addad2026b} is trained with 5 seeds for 300 PPO iterations of $8\times8$ ($3\times3$) or $6\times6$ episodes, with the hyperparameters of \cite{addad2026b}; the reported cost of RL is the mean over seeds of the per-instance costs.

\paragraph{Baselines.} Random choice in the conflict sets; six dispatching rules (EST/FIFO, EDD, least slack, SPT, most work remaining (MWKR), and MWKR counting only the work after the operation); MPC-1, a myopic one-round MPC (exhaustive over the 1\,680 sequences on $3\times3$ shops, best of 3\,000 random sequences otherwise); and MPC-1+, the one-round MPC of \cite{addad2026a} whose pool contains the rule schedules and 300 random-priority Giffler--Thompson schedules and whose objective has a terminal term. Every baseline's release offset (and the terminal weight of MPC-1+) is tuned on the tuning instances.

\paragraph{Certificates.} One \emph{common} certificate per test instance is used for all methods: reference mode (exhaustive on $3\times3$, 5\,000 local-search moves otherwise), candidate pool of the rule modes and 30 random Giffler--Thompson modes, greedy certified set, $\pbar=p$ and $\kappa=0$ unless stated otherwise. Each method is evaluated twice on the same instances and realizations: uncertified under the monitor, and certified through the envelope shield ($K=20$ for RL, $K=0$ for the deterministic baselines).

\paragraph{Runs.} Four evaluations are reported: (i) plain training, nominal certificate; (ii) certified training, nominal certificate; (iii) the policies of (i) with $\kappa=1$; (iv) the policies of (i) with $\delta=0.1$ and $\kappa=1$. The baselines and the plain-training policies are identical across (i), (iii) and (iv) (their uncertified costs coincide to machine precision), and the baselines are identical in (i) and (ii).

\paragraph{Statistics.} Paired comparisons over the 40 test instances report the relative reduction of the mean cost, the 95\% percentile bootstrap interval of the mean paired difference (10\,000 resamples; \emph{significant} when it excludes zero), the geometric mean of the per-instance cost ratio with its bootstrap interval, and the share of instances won. These intervals resample instances with the seed-averaged policy fixed; for certified versus plain training we also compare the five per-seed mean costs of each arm (Welch test).

%==============================================================================
\section{Results}\label{sec:results}
%==============================================================================

\subsection{An example}
\begin{figure}[!htbp]
\centering
\includegraphics[width=0.97\textwidth]{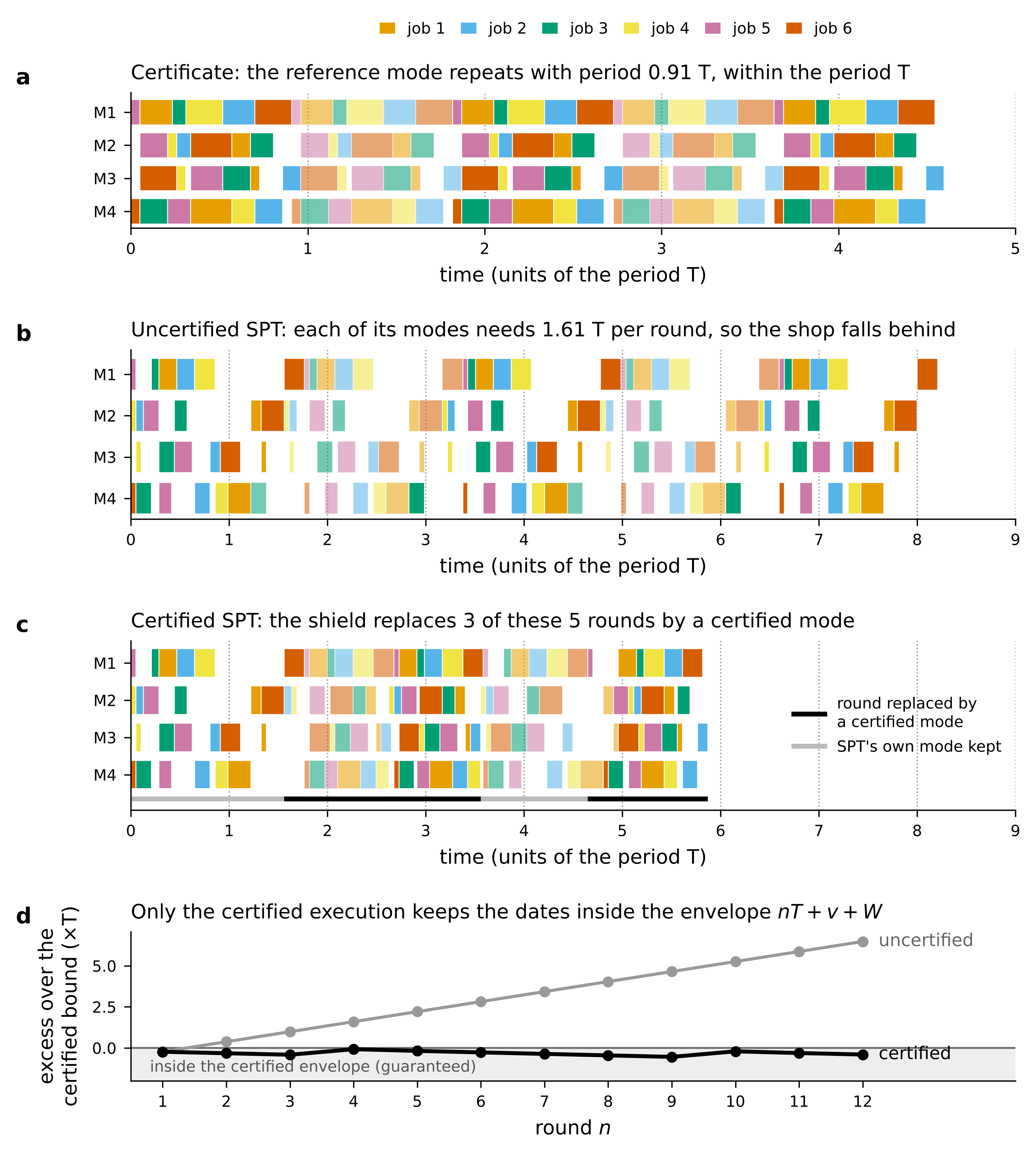}
\caption{Certificate and shield on a $6\times4$ instance (exact durations). (a)~Reference mode of the certificate, repeated: period $0.91\,T$. (b)~Uncertified SPT: its modes need $1.61\,T$ per round. (c)~SPT through the envelope shield: black segments mark the rounds whose mode was replaced by a certified one. (d)~Largest excess of the state over the envelope $nT+v+W$, in units of $T$, over twelve rounds.}
\label{fig:example}
\end{figure}

Figure~\ref{fig:example} shows a certificate at work on a $6\times4$ instance. The reference mode repeats with period $0.91\,T$, i.e.\ at the machine bound \eqref{eq:lb}. SPT, uncertified, chooses modes that need $1.61\,T$ per round, so the shop falls behind by more than half a period per round and the dates are outside the envelope from the second round on. Through the shield, three of the first five rounds of SPT are replaced by certified modes, and the excess over the certified bound stays non-positive for all twelve rounds.

\subsection{Existence of certificates}
Table~\ref{tab:cert} summarizes the certificates. On $3\times3$ shops, where the reference mode is exact, 62\% of the instances have a mode that sustains the demand period; on the others no single mode does (the largest certified period is $1.48\,T$), either because a job's own work exceeds $T$ or because the routes interact so that no order of the operations leaves slack. On $6\times4$ and $10\times5$ shops every instance is certified at $T$, and the local search reaches the machine bound $0.909\,T$ on the median instance. The certified sets contain a median of 22, 8 and 7 modes. In a separate check on the transfer test sets of \cite{addad2026b}, nominal certificates at $T$ were found for 100\%, 91\%, 95\% and 50\% of the $15\times8$, $20\times10$, $30\times12$ and $50\times20$ instances, where a longer local search might certify more instances.

\begin{table}[!htbp]
\centering
\caption{Certificates on the 40 test instances of each shop size (the instances are the same with exact and random durations). Margin: $T/\lambda(\At(d^\star))-1$, the largest $\delta$ that keeps $T_c=T$.}
\label{tab:cert}
\small
\begin{tabular}{l c c c c c}
\toprule
Shop & reference & certified & median & margin: & $|S|$: median\\
 & search & at $T$ & $\lambda(\At(d^\star))/T$ & median (min) & (range)\\
\midrule
$3\times3$ & exhaustive & 62\% & 0.964 & 3.7\% ($-32\%$) & 22 (3--45)\\
$6\times4$ & local & 100\% & 0.909 & 10\% (0.6\%) & 8 (1--31)\\
$10\times5$ & local & 100\% & 0.909 & 10\% (10\%) & 7 (1--25)\\
\bottomrule
\end{tabular}
\end{table}

\subsection{How the baselines behave against the certificate}
\begin{figure}[!htbp]
\centering
\includegraphics[width=\textwidth]{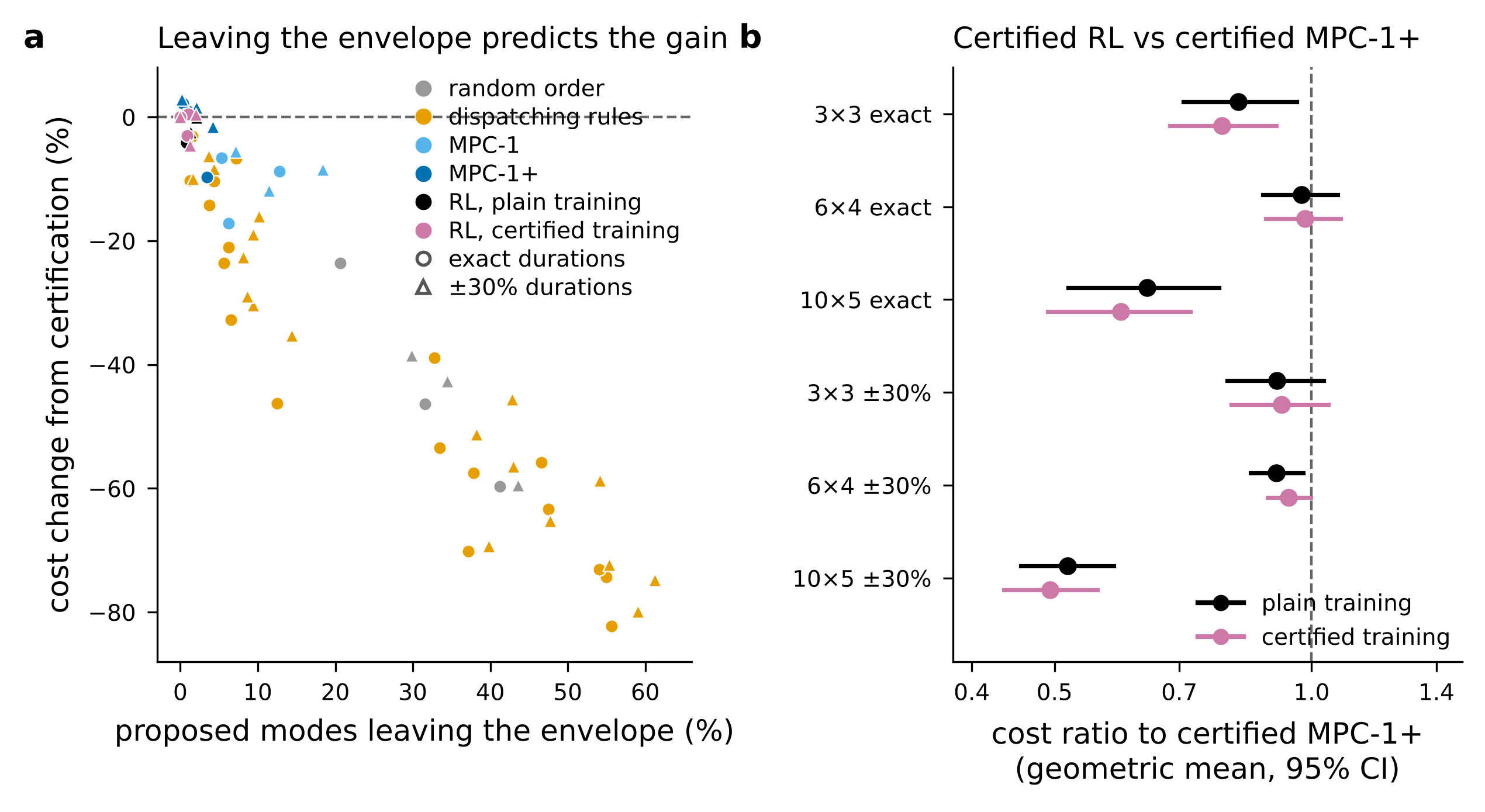}
\caption{(a)~Each point is one method in one setting: share of its proposed modes that would leave the envelope (monitored, uncertified) against the change of its mean test cost when it runs through the envelope shield; circles: exact durations, triangles: $\pm30\%$. (b)~Certified RL against certified MPC-1+: geometric mean over the 40 test instances of the per-instance cost ratio (RL cost is the mean over 5 seeds), with 95\% bootstrap intervals.}
\label{fig:cert}
\end{figure}

Table~\ref{tab:leave} gives, for every method and setting, the share of rounds in which its proposed mode would leave the envelope and the change of its mean cost when it runs through the shield. Figure~\ref{fig:cert}a plots one against the other.

\begin{table}[!htbp]
\centering
\caption{Behaviour of each method against the common nominal certificate: share of proposed modes that would leave the envelope (uncertified, monitored) / change of the mean test cost when the method runs through the envelope shield. RL: the greedy policy of plain training (mean of 5 seeds); RL$_c$: certified training.}
\label{tab:leave}
\scriptsize
\setlength{\tabcolsep}{3.5pt}
\begin{tabular}{l cccccc}
\toprule
& \multicolumn{3}{c}{exact durations} & \multicolumn{3}{c}{$\pm30\%$ durations}\\
\cmidrule(lr){2-4}\cmidrule(lr){5-7}
Method & $3\times3$ & $6\times4$ & $10\times5$ & $3\times3$ & $6\times4$ & $10\times5$\\
\midrule
Random order & 31.6 / $-46.4$ & 41.2 / $-59.7$ & 20.6 / $-23.6$ & 34.4 / $-42.6$ & 43.6 / $-59.5$ & 29.8 / $-38.5$\\
EST/FIFO & 3.8 / $-14.2$ & 12.5 / $-46.3$ & 7.2 / $-6.7$ & 4.3 / $-8.4$ & 14.4 / $-35.3$ & 10.2 / $-16.1$\\
EDD & 37.8 / $-57.5$ & 55.0 / $-74.3$ & 46.6 / $-55.9$ & 43.0 / $-56.5$ & 61.3 / $-74.8$ & 54.1 / $-58.7$\\
Least slack & 33.4 / $-53.5$ & 47.5 / $-63.3$ & 32.8 / $-38.9$ & 38.2 / $-51.2$ & 47.8 / $-65.3$ & 42.8 / $-45.6$\\
SPT & 37.2 / $-70.2$ & 55.6 / $-82.2$ & 54.1 / $-73.1$ & 39.8 / $-69.3$ & 59.1 / $-79.9$ & 55.4 / $-72.3$\\
MWKR & 6.2 / $-21.0$ & 4.4 / $-10.4$ & 1.6 / $-3.1$ & 9.4 / $-30.4$ & 9.4 / $-19.0$ & 3.7 / $-6.3$\\
MWKR (after op.) & 6.6 / $-32.8$ & 5.6 / $-23.6$ & 1.2 / $-10.3$ & 8.6 / $-29.0$ & 8.1 / $-22.7$ & 1.6 / $-10.0$\\
MPC-1 & 12.8 / $-8.8$ & 6.2 / $-17.2$ & 5.3 / $-6.6$ & 18.4 / $-8.5$ & 11.4 / $-11.9$ & 7.1 / $-5.5$\\
MPC-1+ & 0.9 / $+1.0$ & 3.4 / $-9.7$ & 0.3 / $+2.2$ & 4.2 / $-1.6$ & 2.1 / $+1.5$ & 0.2 / $+2.8$\\
\midrule
RL & 0.6 / $+0.4$ & 0.8 / $-4.1$ & 0.0 / 0.0 & 2.1 / $-0.1$ & 1.3 / $-2.4$ & 0.0 / 0.0\\
RL$_c$ & 1.0 / $+0.5$ & 0.9 / $-3.0$ & 0.0 / 0.0 & 2.0 / $+0.3$ & 1.3 / $-4.6$ & 0.0 / 0.0\\
\bottomrule
\end{tabular}
\end{table}

\paragraph{The certificate is a diagnostic.} Over the 54 baseline-setting pairs, the leave share and the cost change are strongly anti-correlated (Spearman $\rho=-0.92$, Figure~\ref{fig:cert}a). EDD, least slack and SPT propose an unsustainable mode in 33--61\% of the rounds; the shield replaces it by the cheapest certified mode, and their cost falls by 39--82\%. Random order leaves the envelope in 21--44\% of the rounds and becomes 24--60\% cheaper. The bad behaviour of these rules on repetitive shops is thus largely a failure to sustain the demand, which the certificate detects and repairs. MPC-1 leaves the envelope in 5--18\% of the rounds and gains 5--17\%.

\paragraph{MPC-1+ is nearly sustainable.} Its terminal term penalizes late machine free dates, and it leaves the envelope in only 0.2--4.2\% of the rounds. Certification changes its cost by $-9.7\%$ to $+2.8\%$: it helps on $6\times4$ with exact durations and stays within $\pm3\%$ elsewhere, where it can hurt because the certified mode that replaces an unsustainable one is chosen by its nominal round cost, which can be worse for the due dates than what MPC-1+ proposed.

\paragraph{The learned policy is the most sustainable controller.} Without any notion of the certificate during training, the greedy policy leaves the envelope in at most 2.1\% of the rounds, less than MPC-1+ in every setting, and never on the $10\times5$ shops, where its largest excess is $-0.42\,T$ (exact) and $-0.29\,T$ (noisy): the state stays strictly inside the envelope. Certification therefore costs it almost nothing ($-4.1\%$ to $+0.4\%$, and exactly zero on $10\times5$).

\subsection{Certified controllers}
Table~\ref{tab:vsmpc} compares certified RL with the best certified baseline, which is MPC-1+ in all six settings (Figure~\ref{fig:cert}b). Certified RL has a lower mean cost in every setting, by 8--56\%; the difference is significant in five settings for plain training and three for certified training. On the $10\times5$ shops it costs about half as much as certified MPC-1+ and wins 75--93\% of the instances. On $6\times4$ with exact durations the mean gain rests on a few instances on which MPC-1+ does badly: the geometric mean ratio is 0.97--0.98 and MPC-1+ wins about half of the instances. Against \emph{uncertified} MPC-1+, the strongest uncertified baseline, certified RL has a 7--55\% lower mean cost.

The shield adds little to the decision time: certified RL decides in 0.20--0.47\,ms per round (uncertified: 0.17--0.53\,ms; the differences are within timing noise), against 15--20\,ms for MPC-1+ with or without the shield. For a deterministic rule the shield doubles a decision time of about 0.05\,ms.

\begin{table}[!htbp]
\centering
\caption{Certified RL against certified MPC-1+ (nominal certificate). Mean cost of the certified controllers; reduction of the mean cost by RL with the 95\% bootstrap interval of the mean paired difference (bold: excludes zero); geometric mean of the per-instance cost ratio RL/MPC-1+ with its 95\% interval; share of instances won by RL.}
\label{tab:vsmpc}
\scriptsize
\setlength{\tabcolsep}{3pt}
\resizebox{\textwidth}{!}{%
\begin{tabular}{l r rrrr rrrr}
\toprule
& \multicolumn{1}{c}{MPC-1+} & \multicolumn{4}{c}{RL, plain training} & \multicolumn{4}{c}{RL, certified training}\\
\cmidrule(lr){2-2}\cmidrule(lr){3-6}\cmidrule(lr){7-10}
Setting & cost & cost & reduction [CI] & geo.\ ratio [CI] & wins & cost & reduction [CI] & geo.\ ratio [CI] & wins\\
\midrule
$3\times3$ exact & 9\,821 & 8\,892 & 9.5\% [$-406$, 2\,551] & 0.82 [0.71, 0.96] & 63\% & 9\,009 & 8.3\% [$-435$, 2\,204] & 0.79 [0.68, 0.91] & 65\%\\
$6\times4$ exact & 12\,868 & 10\,852 & \textbf{15.7\%} [126, 4\,401] & 0.97 [0.88, 1.07] & 38\% & 10\,839 & 15.8\% [$-0$, 4\,670] & 0.98 [0.88, 1.08] & 50\%\\
$10\times5$ exact & 47\,452 & 22\,158 & \textbf{53.3\%} [12\,423, 40\,770] & 0.64 [0.52, 0.78] & 75\% & 20\,729 & \textbf{56.3\%} [14\,081, 41\,940] & 0.60 [0.49, 0.72] & 83\%\\
$3\times3$ $\pm30\%$ & 12\,064 & 10\,098 & \textbf{16.3\%} [359, 4\,034] & 0.91 [0.80, 1.03] & 50\% & 10\,722 & 11.1\% [$-73$, 2\,993] & 0.92 [0.81, 1.05] & 43\%\\
$6\times4$ $\pm30\%$ & 17\,267 & 15\,611 & \textbf{9.6\%} [55, 3\,233] & 0.91 [0.85, 0.98] & 70\% & 15\,550 & \textbf{9.9\%} [295, 3\,411] & 0.94 [0.89, 1.00] & 68\%\\
$10\times5$ $\pm30\%$ & 61\,764 & 30\,834 & \textbf{50.1\%} [22\,972, 39\,553] & 0.52 [0.46, 0.59] & 93\% & 29\,549 & \textbf{52.2\%} [24\,204, 40\,658] & 0.49 [0.44, 0.56] & 90\%\\
\bottomrule
\end{tabular}}
\end{table}

\subsection{Certified training}
Table~\ref{tab:train} compares the policies trained inside the shield with those of plain training. During certified training the shield rejects on average 0.6\% ($10\times5$ exact) to 4.2\% ($3\times3$ noisy) of the proposed modes per iteration, and falls back to the certified set in 0.1--2.7\% of the rounds; with exact durations no training round starts outside the envelope. The resulting policies are 4--6\% cheaper on the $10\times5$ shops (winning 80--83\% of the instances) and 6\% more expensive in mean on $3\times3$ with noise, where the geometric mean ratio is unchanged; elsewhere the differences are below 1.5\%. These intervals hold the seed-averaged policies fixed, while the spread of the mean cost between seeds is 3--18\%. Compared seed against seed, no difference is significant ($p=0.16$--$0.90$). Certified training is 1.6--4.1 times slower: it builds a certificate for every training instance and checks every proposed mode. We conclude that training inside the shield is safe, in the sense that it does not degrade the policy, but its benefit is not established with five seeds; the gain on the largest shops would deserve more seeds.

\begin{table}[!htbp]
\centering
\caption{Certified versus plain training. Change of the mean cost (positive: certified training cheaper), deployed with the shield; significance of the instance bootstrap; geometric mean of the per-instance ratio (certified/plain) with its 95\% interval; Welch $p$-value on the five per-seed mean costs (uncertified deployment); training time ratio.}
\label{tab:train}
\small
\begin{tabular}{l r c c c c}
\toprule
Setting & change & instance bootstrap & geo.\ ratio [95\% CI] & seed-level $p$ & time\\
\midrule
$3\times3$ exact & $-1.3\%$ & n.s. & 0.957 [0.900, 1.004] & 0.75 & $4.0\times$\\
$6\times4$ exact & $+0.1\%$ & n.s. & 1.009 [0.973, 1.048] & 0.90 & $1.9\times$\\
$10\times5$ exact & $+6.4\%$ & sig. & 0.932 [0.896, 0.973] & 0.30 & $1.6\times$\\
$3\times3$ $\pm30\%$ & $-6.2\%$ & sig. & 1.013 [0.969, 1.068] & 0.16 & $4.1\times$\\
$6\times4$ $\pm30\%$ & $+0.4\%$ & n.s. & 1.034 [0.993, 1.074] & 0.82 & $1.9\times$\\
$10\times5$ $\pm30\%$ & $+4.2\%$ & sig. & 0.954 [0.935, 0.974] & 0.42 & $1.6\times$\\
\bottomrule
\end{tabular}
\end{table}

\subsection{Random durations: robust and widened certificates}\label{sec:robust}
With $\pm30\%$ durations and a nominal certificate ($\pbar=p$), Proposition~\ref{prop:env} does not apply. Table~\ref{tab:robust} reports the share of shielded rounds that start outside the envelope. With the nominal certificate it is 0--1.0\% for RL, 0.1--2.2\% for MPC-1+, 1.5--8.0\% for MPC-1, and up to 11\% for the rules. It decreases with the shop size: the load of a machine is a sum of $J$ independent durations, so its relative fluctuation shrinks with $J$, and a mode with a 10\% margin on the bottleneck is less often overloaded.

\begin{table}[!htbp]
\centering
\caption{Random durations ($\pm30\%$): share of shielded rounds that start outside the claimed envelope (\%), for three certificates applied to the same policies and baselines. Heuristics: random order and the six rules (mean and maximum over the seven). Last rows: certification at $T$, and mean change of cost of the seven heuristics due to the shield (exact / $\pm30\%$ durations).}
\label{tab:robust}
\small
\setlength{\tabcolsep}{4pt}
\resizebox{\textwidth}{!}{%
\begin{tabular}{l ccc ccc ccc}
\toprule
& \multicolumn{3}{c}{nominal ($\delta=0,\kappa=0$)} & \multicolumn{3}{c}{wide ($\delta=0,\kappa=1$)} & \multicolumn{3}{c}{robust and wide ($\delta=0.1,\kappa=1$)}\\
\cmidrule(lr){2-4}\cmidrule(lr){5-7}\cmidrule(lr){8-10}
& $3\times3$ & $6\times4$ & $10\times5$ & $3\times3$ & $6\times4$ & $10\times5$ & $3\times3$ & $6\times4$ & $10\times5$\\
\midrule
RL (plain training) & 0.97 & 0.50 & 0 & 0 & 0 & 0 & 0 & 0 & 0\\
RL (certified training) & 1.00 & 0.26 & 0 & -- & -- & -- & -- & -- & --\\
MPC-1+ & 2.19 & 0.81 & 0.12 & 0 & 0 & 0 & 0 & 0 & 0\\
MPC-1 & 8.00 & 5.19 & 1.50 & 0.19 & 0.12 & 0 & 0 & 0 & 0\\
Heuristics, mean & 6.91 & 5.81 & 3.33 & 1.29 & 1.49 & 0.60 & 0.13 & 0.04 & 0.02\\
Heuristics, max & 10.50 & 11.00 & 5.81 & 3.38 & 3.12 & 1.88 & 0.38 & 0.12 & 0.06\\
\midrule
Certified at $T$ & 62\% & 100\% & 100\% & 62\% & 100\% & 100\% & 42\% & 80\% & 100\%\\
Heuristics, cost change, exact & $-42.2$ & $-51.4$ & $-30.2$ & $-18.5$ & $-18.3$ & $-4.6$ & $-14.2$ & $-17.2$ & $-5.7$\\
Heuristics, cost change, $\pm30\%$ & $-41.1$ & $-50.9$ & $-35.4$ & $-17.3$ & $-17.3$ & $-6.9$ & $-13.9$ & $-18.1$ & $-8.8$\\
\bottomrule
\end{tabular}}
\end{table}

\paragraph{The slack $\kappa$ moves the edge of the envelope.} With $\kappa=1$ alone, RL and MPC-1+ have no violation in any setting, and certification at $T$ keeps its nominal level. These controllers stay about a period below the edge, and the slack absorbs the noise. The heuristics are different: the shield accepts their modes whenever the nominal prediction lands just under the edge, so they are kept \emph{at} the edge and the noise pushes them over in up to 3.4\% of the rounds. The wider envelope also removes most of the repair: the mean cost change of the heuristics falls from $-30\%$ to $-51\%$ to $-5\%$ to $-19\%$, and RL, MPC-1+ and MPC-1 are (almost) never shielded, so that their certified and uncertified costs coincide. The comparison of certified RL with certified MPC-1+ is then that of the uncertified controllers: RL is cheaper in mean by 6--52\%, significantly on both $10\times5$ settings and on $3\times3$ with noise.

\begin{figure}[!htbp]
\centering
\includegraphics[width=4.4in]{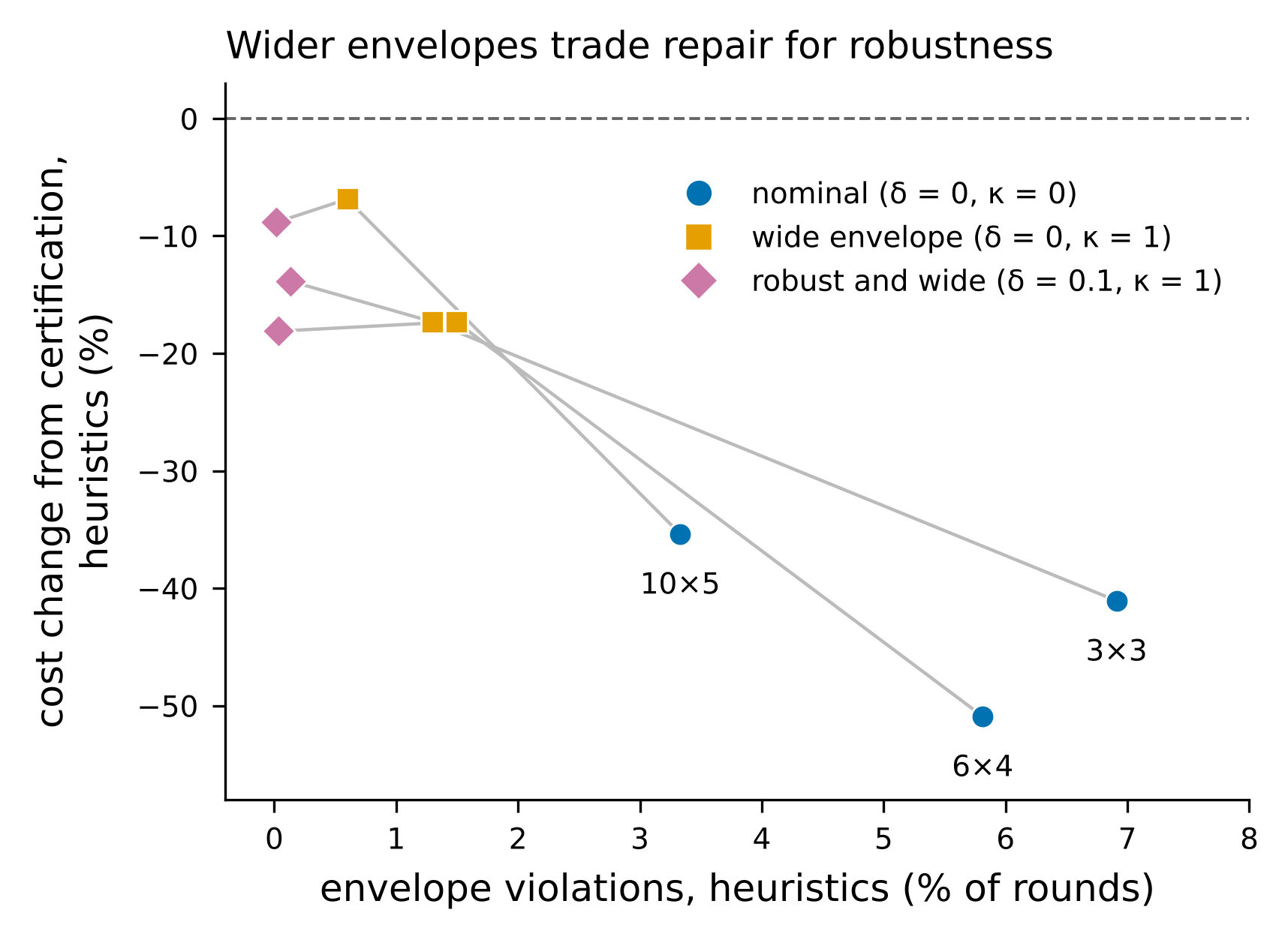}
\caption{Trade-off between robustness and repair for the seven heuristics (random order and six rules) on the noisy settings: mean share of shielded rounds that start outside the envelope against the mean change of cost due to the shield, for the three certificates of Table~\ref{tab:robust}. Grey lines join the three certificates of one shop size.}
\label{fig:robust}
\end{figure}

\paragraph{The margin $\delta$ adds a buffer inside the edge.} With $\delta=0.1$, the test predicts each round with durations 10\% longer than nominal, so an accepted state lands below the edge; this brings the heuristics down to at most 0.4\% of violations. The price is certification: by Remark~\ref{rem:robust}, $\delta=0.1$ uses the whole margin of the demand period, and the share of instances certified at $T$ falls to 42\% ($3\times3$) and 80\% ($6\times4$). The margin has little effect on how often the shield acts. Figure~\ref{fig:robust} summarizes the trade-off.

%==============================================================================
\section{Discussion}\label{sec:disc}
%==============================================================================

\paragraph{Two roles of the shield.} The experiments show that the shield plays two roles that pull in different directions. As a \emph{guarantee} it should be wide enough to absorb disturbances, which is what $\kappa$ and $\delta$ provide. As a \emph{repair mechanism} for controllers that drift towards unsustainable schedules it should be tight, because it acts only when the state approaches the edge. Proposition~\ref{prop:env} allows the two to be separated: the acceptance test can use a tight envelope ($\kappa_{\mathrm{test}}=0$) while the claimed envelope is wide ($\kappa_{\mathrm{claim}}=1$). A mode accepted by the tight test leaves the state inside the tight envelope, hence inside the wide one, and a fallback mode of $S$ never increases the excess over the envelope when the durations are at most $\pbar$; the wide envelope is therefore still guaranteed, while the shield intervenes as early as the nominal one. Every controller would be kept about a period below the claimed edge, which is the buffer that the learned policy and MPC-1+ already keep on their own, without spending the margin of the demand period on $\delta$. Measuring how many violations of the wide envelope remain for the rules under this two-threshold shield is the natural next experiment.

\paragraph{What the learned policy learned.} The policy of \cite{addad2026b} was trained only to minimize the tracking cost \eqref{eq:cost}, yet it stays inside the certified envelope more consistently than any baseline, and certification is almost free for it. A quadratic cost on lateness, summed over rounds, penalizes the linear growth of the backlog more than any one-round criterion does, and the policy appears to have internalized sustainability from it. The certificate makes this property checkable on every instance, instead of inferred from mean costs.

\paragraph{Limitations.} (i) Under random durations beyond $\pbar$ the guarantee is empirical (a measured violation rate), not formal; a formal guarantee for $\pm30\%$ durations requires $\delta=0.3$, which certifies only a period of about $1.18\,T$ or more and thus allows the backlog to grow by $0.18\,T$ per round. A probabilistic certificate, based on the distribution of the cycle means rather than on entrywise bounds, would be more informative. (ii) The reference mode is found by local search on the larger shops; a failure to certify an instance at $T$ may be a failure of the search, and certifying a periodic switching among several modes, rather than a single reference mode, could certify more instances. (iii) The certified set and the fallback are chosen by nominal cost; choosing the fallback with the policy, or with a short look-ahead, should reduce the cost of certification for MPC-like controllers. (iv) All results concern one family of random instances, one-round MPC baselines and five training seeds.

%==============================================================================
\section{Conclusion}
%==============================================================================

The max-plus formulation of reinforcement learning for repetitive discrete event systems \cite{addad2026a,addad2026b} comes with a certificate. Maximum cycle means decide whether a set of schedules can sustain the demand period, a Kleene star turns such a set into an invariant envelope of the event dates, and a shield that checks one simulated round keeps any controller inside it. Measured with one common certificate, dispatching rules fail mostly because they do not sustain the demand, and the shield repairs them; a one-round MPC with a terminal term is nearly sustainable; and the learned neural policy is the most sustainable controller of all, so that its certified version keeps its advantage over the certified MPC at a fraction of the decision time. Under random durations, a widened envelope makes violations disappear for the learned policy, but a tight test is needed to keep repairing weaker controllers, which suggests separating the envelope that is tested from the one that is claimed.

\section*{Acknowledgments and use of AI tools}
The implementation, the analysis scripts and parts of the text were developed with the help of an AI assistant (Claude, Anthropic); the author defined the research questions, ran the experiments and is responsible for the content.

\end{document}